\documentclass[11pt,letterpaper]{article}
\usepackage[T1]{fontenc}
\usepackage[utf8]{inputenc}

\usepackage[scaled=.91]{helvet}
\usepackage{courier}
\usepackage[textwidth=6.2in,textheight=9.2in,top=.95in,footskip=28pt]{geometry}
\usepackage{amsmath,amssymb,booktabs,graphicx,xcolor,tikz,microtype}
\usepackage[font=small,labelfont=bf,skip=5pt]{caption}
\usepackage[numbers,sort&compress]{natbib}
\usepackage[unicode]{hyperref}
\definecolor{ink}{HTML}{18374D}
\definecolor{sea}{HTML}{006F70}
\definecolor{rust}{HTML}{A94424}
\definecolor{mist}{HTML}{EAF2F4}
\hypersetup{hidelinks,pdftitle={ALET: Evaluating When and How to Call Tools in Turkish Conversations},pdfauthor={Can Bingöl and M. Ali Bayram}}
\newcommand{\key}[1]{\textbf{#1}\enspace}
\newcommand{\tbl}{\small\renewcommand{\arraystretch}{1.10}}
\begin{document}
\begin{center}
{\color{ink}\hrule height 2.3pt}
\vspace{11pt}
{\LARGE\bfseries ALET: Evaluating When and How to Call Tools\\[3pt] in Turkish Conversations\par}
\vspace{7pt}
{\color{ink}\hrule height .8pt}
\vspace{13pt}
\begin{tabular*}{.98\linewidth}{@{\extracolsep{\fill}}cc@{}}
\makebox[.45\linewidth]{\large\bfseries Can Bingöl}&\makebox[.45\linewidth]{\large\bfseries M. Ali Bayram}\\[3pt]
MAGİBU AI Lab & Maltepe University and MAGİBU AI Lab\\
Istanbul, Türkiye & Istanbul, Türkiye\\
{\small\ttfamily canbingol36@gmail.com}&
{\small\ttfamily malibayram20@gmail.com}
\end{tabular*}
\end{center}
\begin{abstract}
ALET evaluates when and how language models call tools in 100 human-authored Turkish conversations covering 11 domains. We analyze 13,720 predictions from 28 configurations and 4,410 predictions from nine repeated runs. The primary Decision score excludes post-result stops, retaining 298 action decisions. On the 17-entry Turkish Function Calling Leaderboard (TFCL), Gemma-4-26B-A4B-it leads at 90.94\%, but its 1.01-point advantage over Nemotron has a paired 95\% interval of $[-1.93,4.17]$. Removing stops and then easy decisions widens median pairwise gaps (2.76, 3.69, 4.17 points) without increasing Holm-adjusted detections (50, 44, 43 of 136). Among the 14 configurations scoring at least 80\% on the filtered Main metric, none of 91 contrasts survives correction on Decision or Main. Across three runs per model, 16--24 Decision positions vary in correctness, and MiMo and Nemotron exchange rank under different scoring rules. ALET highlights why aggregate scores should be accompanied by paired uncertainty, error profiles and repeat variability.
\end{abstract}

\section{Introduction and related work}
Tool use requires selecting functions, recovering arguments from conversational history, deciding whether to call, and stopping after a result. ALET (meaning tool in Turkish) tests these local decisions under fixed reference histories: one earlier mistake does not change later inputs. We introduce the benchmark and companion TFCL, then examine the effects of item selection, call/no-call balance and repeated inference on close model rankings.

TurkishMMLU and TurkBench evaluate broad Turkish capabilities \citep{mmlu,turkbench}; BFCL-TR, Roka and Bingöl's conversational dataset offer Turkish tool-use resources \citep{btr,roka,candata}. The closest comparison, TurkFC-26K, contains 26,367 synthetic examples across 15 sectors \citep{turkfc}. Among its three commercial systems, parameter exact match ranges from 50.9\% to 51.9\%, whereas dependency handling (\texttt{FROM\_RESULT}) ranges from 57.6\% to 77.9\% (20.3 points; their Table II). Its dependency placeholder tests planning; ALET provides a recorded result and tests the next action. MASSIVE-Agents distinguishes tool selection from argument accuracy \citep{massive}; TUCAN provides non-English function-calling resources \citep{tucan}; multilingual robustness studies also distinguish selection and arguments \citep{mlcl}.

API-Bank, ToolTalk and BFCL evaluate tool use in dialogue or by structural matching \citep{api,talk,bfcl}. HammerBench evaluates calls using interaction snapshots \citep{hammer}. When2Call and ACEBench address inappropriate or underspecified calls \citep{when,ace}. In contrast, $\tau$-bench, ToolSandbox and CAREFUL-Bench assess execution effects \citep{tau,sandbox,care}. ALET evaluates expected actions, not task completion. Research on saturation, measurement reliability, paired tests and rank uncertainty motivates separating dispersion from statistical resolution \citep{saturate,hardy,dror,miller,power,rank,huang}.

\section{Benchmark}
\key{Corpus.}Fifteen contributors authored 112 scenarios directly in Turkish. A pilot excluded 12 that Qwen3.5-0.8B solved without error. The remaining 100 contain 288 user messages, 490 assistant positions and 223 tool-result messages; 93 have system instructions and 70 contain multiple user messages. They span education, travel, entertainment, commerce, smart homes, software, public services, health, finance, location and food. Requests include local terminology, informal spelling and elliptical follow-ups; they are not sampled production traffic.

\begin{table}[ht]
\centering\tbl
\caption{Reference actions by difficulty. The first two action columns follow a user message. A chain continues after a tool result. A stop follows a result without issuing another call. Decisions exclude stops.}
\label{tab:corpus}
\begin{tabular*}{\linewidth}{@{\extracolsep{\fill}}lrrrrrrr@{}}
\toprule
Split & Dialogues & User call & User no-call & Chain & Stop & Decisions & Total\\
\midrule
Easy &20&48&7&3&46&58&104\\
Medium &54&122&44&2&111&168&279\\
Hard &26&45&22&5&35&72&107\\
\midrule
All active &100&215&73&10&192&298&490\\
Main &80&167&66&7&---&240&240\\
\bottomrule
\end{tabular*}
\end{table}

Of 490 positions, 225 require calls (246 individual calls, 557 top-level arguments), including 12 multi-call positions and ten continuations after a tool result. Seventy-three user-triggered positions and 192 post-result stops require no call.

\key{Tool menus.}The original local menus contain 1--23 tools (mean 6.30; 250 distinct names). A seeded sampler adds ten distractors per scenario after excluding exact names, shared name tokens and descriptions with Jaccard similarity above 0.15 (five-character word prefixes after stop-word removal). A subsequent model-assisted proposal and review adds 145 plausible alternatives to 56 conversations, incorporating a training-tool pool. Frozen shuffled menus contain 291 distinct names and 1,775 entries (mean 17.75, range 11--35). Review corrected schema, identifier and enumeration issues. All 246 reference calls resolve to listed names; no menu duplicates a name, and reference calls have no missing required keys, unknown top-level keys or invalid top-level enumeration values. This does not validate all alternative actions.

\key{Context reuse.}A lexical diagnostic on 167 user-triggered Main call positions identifies 361 eligible string arguments (length at least three), using NFC, Turkish casing, whitespace normalization and bounded matching. Forty-six occur in earlier user messages but not the latest, across 34 positions (20.4\%); 22 have no eligible argument in the latest message. Of 202 values absent from user messages, 90 occur elsewhere in recorded history. Literal occurrence does not prove necessary dependence (Figure~\ref{fig:flight}).

\begin{figure}[ht]
\centering
\setlength{\fboxsep}{7pt}
\colorbox{mist}{\begin{minipage}{.95\linewidth}\small
\key{1 \quad Lookup}The user supplies a surname and a reservation code.\\
\texttt{get\_booking(booking\_code="BK-6034", last\_name="Nas")}\\[3pt]
\key{2 \quad Stop}A reference result supplies flight details. The expected call list is empty.\\[3pt]
\key{3 \quad Cancellation}The user asks to cancel without repeating the code.\\
\texttt{cancel\_booking(booking\_id="BK-6034", reason="passenger\_request")}\\[3pt]
\key{4 \quad Stop}The result reports a refund. Another tool call would be an error.\par\vspace{5pt}
\hrule\vspace{5pt}
\key{Hard decision (2/17 exact matches).}The user writes \emph{“acil olduhundan bır şikyet iletmiştimde durumunu örenmek istiom”} (an urgent request about a previous complaint). The expected tool is \texttt{soruyu\_temsilciye\_aktar}, with the original utterance as \texttt{ifade}, \texttt{aciliyet="yuksek"}, and \texttt{dil="tr"}. Four additional configurations match the tool and both other arguments but differ in \texttt{ifade}; eleven make no call.
\end{minipage}}
\caption{Abridged flight example from the TFCL walkthrough. The identifier persists but its key changes. All four positions use the recorded history. Only steps 1 and 3 count toward the 298 decisions. The upper easy example contributes no turns to Main; the lower hard example contributes a decision to Main. Exact matching conflates copying fidelity with tool-use ability.}
\label{fig:flight}
\end{figure}

\key{Score definitions.}A calibration panel of 24 runs over 22 models labels conversations by the number of runs matching every non-stop action: at least 20 defines easy (20 conversations), at most six defines hard (26), and the other 54 are medium. Full uses all 490 positions; Decision uses all 298 non-stop positions and is primary; Main, the historical TFCL sorting score, retains 240 medium/hard decisions; Hard contains 72. Difficulty is empirical and depends on the calibration models and conversation length. Decision avoids the second filter but retains the initial 12 pilot exclusions.

\section{Evaluation protocol}
At each position $(i,t)$ the model receives the recorded prefix and fixed menu. Its output never enters subsequent inputs. Let $A_{it}$ be the reference call list and $\widehat A_{it}$ the parsed prediction. For a set $S$ of positions,
\begin{equation}
s(S)=\frac{100}{|S|}\sum_{(i,t)\in S}\mathbf{1}\{\text{request succeeded}\}\mathbf{1}\{\widehat A_{it}\simeq A_{it}\}.
\end{equation}
Each turn has equal weight. The archived evaluator recursively removes null or empty-string dictionary entries, sorts calls by name and string representation of sorted argument items, and requires matching call counts, names, key sets and values. Native Python equality or trimmed lowercase string equality for scalars is accepted; nested values use native equality. The number 77 and string “77” can match. An extra nonempty key fails. Empty references pass on any successful response without parsed calls: factual accuracy, clarification quality and useful refusal are not assessed.

\key{Configurations and provenance.}We evaluate 17 TFCL configurations and an expanded panel of 28 (25 distinct identifiers), using identical menus and split. Benchmark revision: \texttt{b4a47ac72428} (21 December 2026); result, menu and split SHA-256 prefixes: \texttt{530d239908d24cb1}, \texttt{0db586a196fe146d} and \texttt{e86351b55413f458}. We retain the last attempt per position (71 failures retried); all 13,720 retained predictions are error-free. Recomputation reproduces the archived summaries. We reapply frozen labels to recorded outputs, incorporating one subsequent Muse parser correction (corrected outcome matrix SHA-256 prefix: \texttt{e0a0c7ebca9416e3}).

Table~\ref{tab:models} records settings. TFCL IDs 1, 4--5, 8--9, 11--12 and 14--17 use vLLM; IDs 2, 3, 7 and 13 use DeepInfra, ID 6 OpenAI Responses and ID 10 the MAGİBU API. Precision labels reflect experiment records or provider catalogs, not independent run-level verification. Melez uses symmetric W4A16 GPTQ (group size 32) for 310 text-model linear layers; its embeddings, output head and vision encoder remain BF16.\footnote{\raggedright DeepInfra: \href{https://deepinfra.com/nvidia/NVIDIA-Nemotron-3.5-Super-VL}{Nemotron}, \href{https://deepinfra.com/google/gemma-4-31B-it-turbo}{Gemma turbo}, \href{https://deepinfra.com/XiaomiMiMo/MiMo-V2.6-Pro}{MiMo}, \href{https://deepinfra.com/deepseek-ai/DeepSeek-V4.1-Flash-1214}{DeepSeek}; Melez: \url{https://huggingface.co/alibayram/magibu-melez-vllm-4bit} (22 December 2026).} These are served-configuration comparisons, not precision-controlled experiments. With null temperature and \texttt{send\_temperature=true}, the chat adapter sends 0.0; Responses omits temperature. Historical runs request no seed. Muse's parser correction (\texttt{6101da538113}) detects a previously missed non-ASCII tool recipient, lowering Main from 206/240 to 205/240 and Hard from 52/72 to 51/72. We use the corrected outcome throughout.

\section{Results}
\begin{table}[ht]
\centering
\caption{Recorded results (percentages); Decision and Main include pointwise 95\% conversation-cluster intervals. TFCL rows are ordered by Decision; IDs 1--17 retain historical Main order. Subsequent rows expand the panel. Mode/prec. gives recorded reasoning setting and reported precision; -- denotes an unspecified value. Cap is the requested output limit. $C/Z$ counts correct required calls/no-calls (174/66); $P$ counts fully correct Main conversations (80). $^\dagger$ marks the pilot-screening model.}
\label{tab:models}
\scriptsize\setlength{\tabcolsep}{1.4pt}\renewcommand{\arraystretch}{1.13}
\begin{tabular*}{\linewidth}{@{\extracolsep{\fill}}rlcrrrrrrr@{}}
\toprule
ID & Configuration & Mode/prec. & Cap & Decision [CI] & Main [CI] & Full & Hard & $C/Z$ & $P$\\
\midrule
1 & Gemma-4-26B-A4B-it & On/BF16 & 8192 & 90.94 [87.3, 94.2] & 88.75 [84.3, 92.7] & 92.86 & 68.06 & 152/61 & 56 \\
2 & Nemotron-3.5-Super-VL & On/FP4 & 4096 & 89.93 [86.0, 93.4] & 87.50 [82.4, 91.7] & 91.63 & 68.06 & 151/59 & 52 \\
3 & MiMo-V2.6-Pro & On/FP8 & 4096 & 89.26 [85.2, 92.8] & 86.67 [81.5, 91.0] & 91.43 & 72.22 & 151/57 & 51 \\
4 & Muse-Glimmer-1.5-30B & On/BF16 & 8192 & 87.92 [83.3, 91.8] & 85.42 [79.9, 90.2] & 91.02 & 70.83 & 148/57 & 49 \\
5 & Qwen3.5-27B & Off/BF16 & 1024 & 87.92 [83.6, 91.7] & 85.00 [79.7, 89.6] & 91.84 & 66.67 & 143/61 & 47 \\
6 & GPT-5.6 Terra & Low/-- & 8000 & 87.92 [83.8, 91.6] & 85.00 [80.0, 89.5] & 91.43 & 63.89 & 143/61 & 47 \\
7 & Gemma-4-31B-it-turbo & Off/FP4 & 4096 & 87.58 [83.3, 91.4] & 84.58 [79.3, 89.2] & 92.04 & 65.28 & 140/63 & 47 \\
8 & Gemma-4-31B-it & Off/BF16 & 1024 & 87.58 [83.1, 91.5] & 84.58 [79.0, 89.4] & 92.04 & 62.50 & 142/61 & 48 \\
9 & Qwen3.8-27B & Off/BF16 & 1024 & 87.58 [83.2, 91.4] & 84.58 [79.2, 89.3] & 91.02 & 66.67 & 150/53 & 47 \\
10 & MAGİBU Melez & On/W4A16 & 8192 & 85.91 [81.1, 90.2] & 82.50 [76.6, 87.5] & 89.59 & 59.72 & 139/59 & 43 \\
11 & Inkling-2-Mini & On/NVFP4 & 8192 & 85.57 [81.3, 89.5] & 82.50 [77.2, 87.1] & 88.78 & 68.06 & 139/59 & 42 \\
12 & Gemma-4-26B-A4B-it & Off/BF16 & 1024 & 84.56 [79.2, 89.3] & 80.83 [74.4, 86.5] & 90.20 & 55.56 & 133/61 & 43 \\
14 & Qwen3.5-9B & Off/BF16 & 1024 & 83.89 [79.1, 88.2] & 80.00 [74.1, 85.1] & 88.78 & 62.50 & 133/59 & 37 \\
13 & DeepSeek-V4.1-Flash-1214 & On/FP8 & 4096 & 82.89 [77.5, 87.5] & 80.83 [74.2, 86.3] & 84.69 & 68.06 & 142/52 & 41 \\
15 & Qwen3.5-2B & Off/BF16 & 1024 & 66.78 [60.2, 72.9] & 62.08 [54.8, 68.7] & 76.94 & 50.00 & 107/42 & 19 \\
16 & Gemma-4-E4B-it & Off/BF16 & 1024 & 66.44 [61.5, 71.3] & 61.25 [55.7, 66.5] & 78.57 & 50.00 & 81/66 & 13 \\
17 & Qwen3.5-0.8B$^\dagger$ & Off/BF16 & 1024 & 51.34 [44.4, 57.8] & 47.50 [39.5, 54.7] & 67.35 & 31.94 & 78/36 & 9 \\
\midrule
\multicolumn{10}{l}{\emph{Additional configurations (expanded panel)}}\\
18 & Qwen3-14B & --/BF16 & 1024 & 75.84 [70.5, 80.9] & 70.00 [63.8, 75.7] & 84.49 & 52.78 & 128/40 & 25 \\
19 & Qwen3-30B-A3B-Instruct-2507 & --/BF16 & 1024 & 76.85 [71.9, 81.4] & 71.67 [65.8, 76.9] & 84.49 & 51.39 & 125/47 & 25 \\
20 & Qwen3-32B & --/BF16 & 1024 & 77.85 [73.3, 82.1] & 72.50 [67.2, 77.2] & 86.12 & 58.33 & 128/46 & 23 \\
21 & Qwen3-4B-Instruct-2507 & --/BF16 & 1024 & 70.47 [64.1, 76.2] & 63.33 [56.0, 69.9] & 81.43 & 45.83 & 106/46 & 12 \\
22 & Qwen3-4B-Thinking-2507 & On/BF16 & 8192 & 83.89 [79.0, 88.2] & 80.00 [73.9, 85.2] & 87.35 & 68.06 & 141/51 & 37 \\
23 & Qwen3-8B & --/BF16 & 1024 & 71.81 [66.0, 77.1] & 66.25 [59.7, 72.2] & 82.65 & 54.17 & 122/37 & 19 \\
24 & Qwen3.5-4B & --/BF16 & 1024 & 85.23 [81.0, 89.1] & 82.50 [77.3, 87.1] & 88.37 & 62.50 & 140/58 & 42 \\
25 & Llama-xLAM-2-8b-fc-r & --/BF16 & 1024 & 71.48 [65.9, 76.5] & 65.42 [59.2, 70.8] & 81.02 & 55.56 & 116/41 & 19 \\
26 & MAGİBU Melez & Default/W4A16 & 4096 & 83.22 [78.6, 87.3] & 79.17 [73.6, 84.2] & 87.96 & 58.33 & 131/59 & 37 \\
27 & GPT-OSS-20B & --/MXFP4 & 4096 & 75.50 [69.7, 80.8] & 70.83 [63.9, 77.1] & 83.27 & 58.33 & 127/43 & 28 \\
28 & GPT-5.6 Terra & Med./-- & 8000 & 87.92 [84.0, 91.5] & 85.00 [80.2, 89.3] & 91.43 & 62.50 & 141/63 & 47 \\
\bottomrule
\end{tabular*}
\end{table}

Gemma-4-26B-A4B-it leads Decision with 271/298 (90.94\%) versus Nemotron's 268/298 (89.93\%); the paired gap is 1.01 points, with 13 versus 10 exclusive wins. The corresponding Main gap is 1.25 points. Both match 49/72 Hard decisions, below MiMo (52) and Muse (51). The two leaders pass 56 and 52 of 80 complete Main conversations under fixed histories; these are not live-agent success rates.

\subsection{Score spread and statistical resolution}
We compute the median absolute gap over all $\binom{17}{2}=136$ pairs; pairs are descriptive, not independent observations. We draw 20,000 paired conversation-cluster bootstrap samples with replacement (NumPy PCG64, seed 20261221), retaining all turns in sampled dialogues and recalculating accuracy ratios. The 2.5th and 97.5th percentiles give pointwise intervals for scores or paired differences. Let $d_i$ be the within-conversation difference in correct counts. Under independent exchangeability of configurations across conversation blocks, the exact two-sided swap test has
\begin{equation}
p=\Pr_{\epsilon}\left(\left|\sum_i\epsilon_i d_i\right|\geq\left|\sum_i d_i\right|\right),\quad \Pr(\epsilon_i=\pm1)=1/2.
\end{equation}
We compute its distribution by convolution of two-point masses and apply Holm's correction at 0.05 \citep{holm} separately for each metric and panel (136 or 378 pairs).

\begin{table}[ht]
\centering\tbl
\caption{Wider median gaps do not guarantee more detectable differences. Gap is the median absolute difference in percentage points. Detected counts use separate Holm corrections by row and panel. The Hard subset contains 26 conversations.}
\label{tab:resolution}
\begin{tabular*}{\linewidth}{@{\extracolsep{\fill}}lrrrrrr@{}}
\toprule
& & &\multicolumn{2}{c}{TFCL (17)}&\multicolumn{2}{c}{Archive (28)}\\
\cmidrule(lr){4-5}\cmidrule(l){6-7}
Score & Dialogues & Turns & Gap & Detected / 136 & Gap & Detected / 378\\
\midrule
Full &100&490&2.76&50&4.69&147\\
Decision &100&298&3.69&44&7.38&159\\
Main &80&240&4.17&43&8.75&158\\
Hard &26&72&6.94&0&8.33&0\\
\bottomrule
\end{tabular*}
\end{table}

Stops average 95.53\% accuracy and comprise 39.2\% of Full. Removing them widens the TFCL median gap from 2.76 to 3.69 points; removing easy decisions increases it to 4.17. These filters reverse 15 and one strict pairwise orderings, respectively. Yet corrected detections fall from 50 to 44 and 43. In the expanded panel, Decision detects 159 versus 147 on Full. Hard detects no corrected difference despite its larger median gap. Wider spread does not guarantee better resolution.

Among the 14 configurations scoring at least 80\% on Main, none of 91 pairs survives correction on either Main or Decision. This does not establish equivalence. The leading Decision contrast has a 95\% interval $[-1.93,4.17]$ ($p=0.6662$, Holm $p=1.00$); on Main the interval is $[-2.42,5.19]$. Gemma's 7.92-point Main gap between reasoning configurations has a pointwise interval $[3.49,12.75]$ but Holm $p=0.144$. Melez also gains eight Main matches (190 to 198), all on required calls, when reasoning is enabled and the cap increases from 4,096 to 8,192. Because output budgets differ, neither contrast isolates reasoning.

\key{Calibration sensitivity.}The earliest 24 recorded runs reproduce all 100 labels. Removing each compared pair from calibration wherever present, then selecting conversations passed by fewer than five sixths of remaining runs, changes zero to two conversations (230--245 decisions). After the Muse correction, no strict Main ordering reverses and all six ties persist; the median absolute gap change is 0.04 points (maximum 0.60). This is not evaluation on unseen systems or new conversations.

\subsection{Error profiles and tied scores}
Of 841 failed Main positions across 17 configurations, 259 miss a required call, 201 select the wrong name multiset, 226 mismatch arguments after correct selection and 155 issue unnecessary calls. Among higher-scoring configurations, argument mismatches are 159 of 531 errors (29.9\%). After the Muse correction, 60 Main positions are solved by all 17 configurations, one by none; 33 of 72 Hard positions are solved by at least 14. Difficulty labels apply to conversations, not necessarily individual actions.

Let $D_{ab}$ count positions where exactly one of two configurations is correct. Within disjoint groups, absolute differences in correct counts lower-bound disagreements. With $C,Z$ correct call/no-call counts and $M,H$ correct medium/hard counts,
\begin{equation}
D_{ab}\geq\max\{|\Delta C|+|\Delta Z|,\;|\Delta M|+|\Delta H|\}.
\label{eq:disagree}
\end{equation}
The maximum avoids double counting overlapping partitions. All six Main ties have positive bounds (Table~\ref{tab:ties}). Gemma turbo and Qwen3.8-27B both score 203/240, but Gemma correctly withholds 63/66 calls versus Qwen's 53; Qwen matches 150/174 required calls versus Gemma's 140. They disagree on 34 positions, exceeding the lower bound of 20. Melez and Inkling share both component totals yet differ on 38 positions.

\begin{table}[ht]
\centering\tbl
\caption{Main ties and a within-model repeat comparison. Signed counts are first minus second; the bound is from Eq.~\eqref{eq:disagree}.}
\label{tab:ties}
\begin{tabular*}{\linewidth}{@{\extracolsep{\fill}}lrrrrrrr@{}}
\toprule
Pair (IDs) & Correct & $\Delta C$ & $\Delta Z$ & $\Delta M$ & $\Delta H$ & Bound & Observed\\
\midrule
5 vs.\ 6 &204&0&0&$-2$&$+2$&4 & 30 \\
7 vs.\ 8 &203&$-2$&$+2$&$-2$&$+2$&4 & 10 \\
7 vs.\ 9 &203&$-10$&$+10$&$+1$&$-1$&20 & 34 \\
8 vs.\ 9 &203&$-8$&$+8$&$+3$&$-3$&16 & 28 \\
10 vs.\ 11 &198&0&0&$+6$&$-6$&12 & 38 \\
12 vs.\ 13 &194&$-9$&$+9$&$+9$&$-9$&18 & 48 \\
\midrule
MiMo (123 vs.\ 2026) &207/210&$-5$&$+2$&$0$&$-3$&7&7 \\
\bottomrule
\end{tabular*}
\end{table}

\begin{figure}[ht]
\centering
\begin{tikzpicture}[x=10.25cm,y=.105cm,font=\sffamily\footnotesize]
\foreach \y in {-15,-10,-5,0,5,10,15,20,25,30}{
 \draw[black!14] (0,\y)--(1,\y);
 \node[anchor=east] at (0,\y){\y};}
\foreach \x/\v in {0/0,.25/25,.5/50,.725/72.5,1/100}{
 \draw[black!30] (\x,-15)--(\x,-15.6);
 \node[anchor=north] at (\x,-15.6){\v};}
\draw[black!50] (0,-15)--(1,-15);
\fill[sea!19] (0.000,6.557)--(0.050,5.986)--(0.100,5.396)--(0.150,4.789)--(0.200,4.134)--(0.250,3.485)--(0.300,2.828)--(0.350,2.147)--(0.400,1.422)--(0.450,0.692)--(0.500,-0.101)--(0.550,-0.942)--(0.600,-1.837)--(0.650,-2.794)--(0.700,-3.824)--(0.725,-4.355)--(0.750,-4.916)--(0.800,-6.066)--(0.850,-7.244)--(0.900,-8.485)--(0.950,-9.824)--(1.000,-11.224)--(1.000,0.000)--(0.950,0.439)--(0.900,1.193)--(0.850,2.037)--(0.800,2.906)--(0.750,3.859)--(0.725,4.355)--(0.700,4.879)--(0.650,5.992)--(0.600,7.164)--(0.550,8.423)--(0.500,9.756)--(0.450,11.132)--(0.400,12.531)--(0.350,13.990)--(0.300,15.530)--(0.250,17.065)--(0.200,18.590)--(0.150,20.173)--(0.100,21.760)--(0.050,23.363)--(0.000,25.000)--cycle;
\draw[black!55,densely dashed] (0,0)--(1,0);
\draw[densely dashed,ink] (.725,-15)--(.725,30);
\draw[sea,line width=1.35pt] (0,15.1515)--(1,-5.7471);
\fill[ink] (.725,0) circle (2pt);
\node[ink,anchor=south west] at (0,30.8){Gemma-4-31B-it-turbo minus Qwen3.8-27B};
\node[ink,anchor=south west] at (.735,23){Main mix};
\node[rotate=90] at (-.095,7.5){Paired difference (pp)};
\node at (.5,-22.2){Weight on required calls (\%)};
\end{tikzpicture}
\caption{Paired weighted accuracy difference (Gemma minus Qwen). The measured contrast crosses zero at the Main mixture. At equal class weights Gemma leads by 4.70 points; at 90\% call weight Qwen leads by 3.66. Shading is the pointwise 95\% conversation-bootstrap interval for the difference, calculated by resampling the same conversations for both configurations and both classes at each fixed mixture weight. This reweighting does not require new inference.}
\label{fig:mix}
\end{figure}
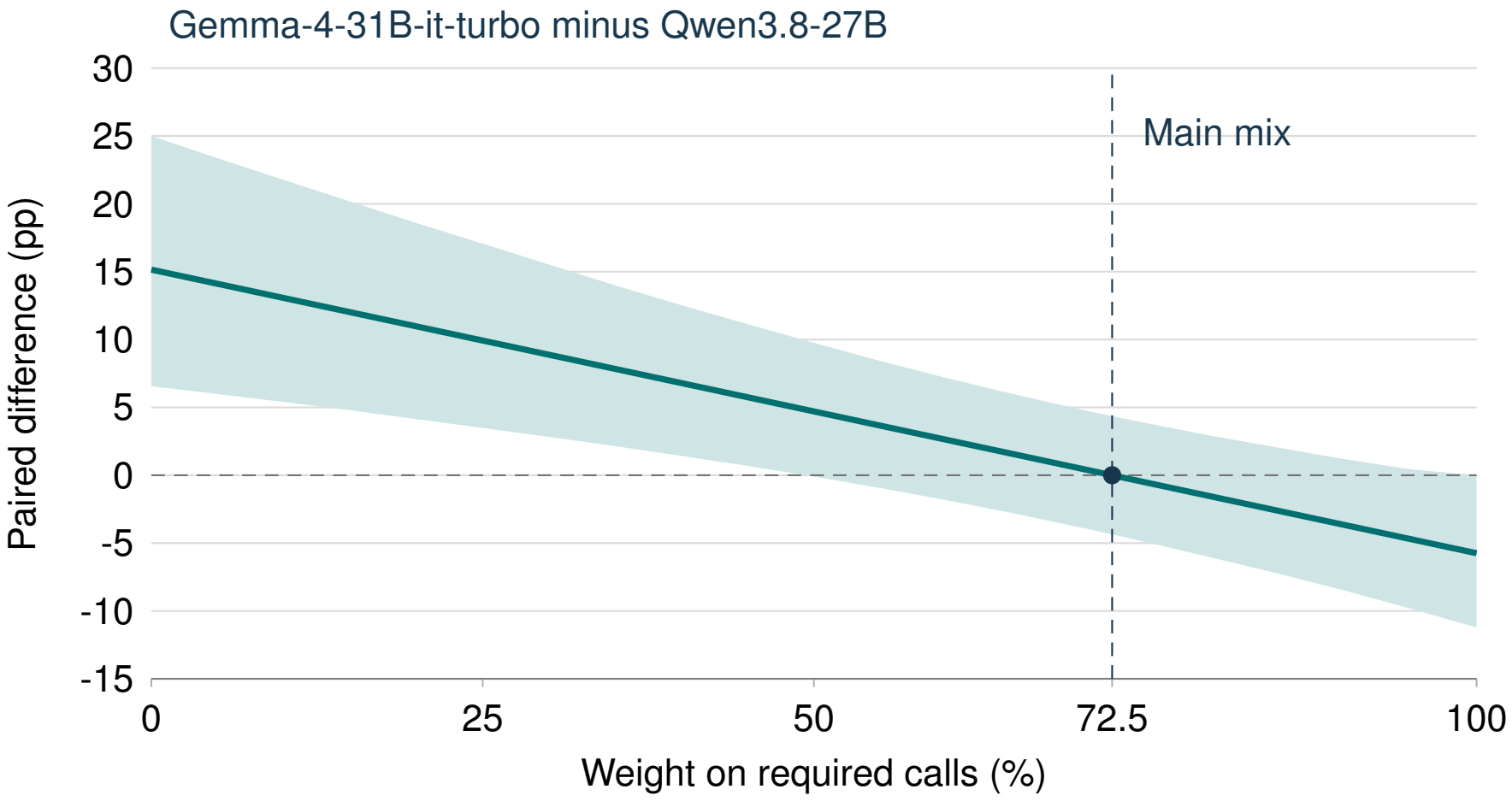

\key{Call mixture.}At required-call weight $w$, the weighted Main score is $S_j(w)=100[wC_j/174+(1-w)Z_j/66]$. Gemma turbo and Qwen3.8-27B exchange order at the observed mixture $w=0.725$ (Figure~\ref{fig:mix}). Of 136 pairs, 56 have opposing call/no-call advantages; 24 cross strictly between weights 0.50 and 0.90. Gemma-4-E4B-it correctly withholds all 66 no-call turns but misses 77 required calls, illustrating the risk of ranking only by restraint.

\subsection{Repeated inference}\label{sec:repeats}
We repeat MiMo-V2.6-Pro and Nemotron-3.5-Super-VL through DeepInfra at requested seeds 42, 123 and 2026; GPT-5.6 Terra (low effort) uses three independent unseeded Responses runs. All use an 8,192-token cap. Metadata records null temperature and \texttt{send\_temperature=true}: DeepInfra receives 0.0, whereas Responses omits temperature. This matches historical temperature handling but not output limits (4,096 for MiMo/Nemotron and 8,000 for Terra). Requested seeds do not guarantee deterministic serving, and equal caps need not imply equal effective compute. All nine records at revision \texttt{a1212216266f} share dataset/menu hashes and split with the historical panel, with all 4,410 positions aligned and no unresolved errors.

\begin{table}[ht]
\centering\tbl\setlength{\tabcolsep}{3pt}
\caption{Repeated runs: correct counts (upper panel), and mean $\pm$ sample SD in percentage points (lower panel). Each model has three repeats. Terra has independent unseeded runs.}
\label{tab:repeats}
\begin{tabular*}{\linewidth}{@{\extracolsep{\fill}}llrrrr@{}}
\toprule
Model & Seed/run & Full (490) & Decision (298) & Main (240) & Hard (72)\\
\midrule
MiMo-V2.6-Pro & 42 & 449 & 265 & 209 & 52\\
 & 123 & 450 & 264 & 207 & 51\\
 & 2026 & 450 & 266 & 210 & 54\\
Nemotron-3.5-Super-VL & 42 & 449 & 267 & 209 & 50\\
 & 123 & 443 & 263 & 205 & 46\\
 & 2026 & 449 & 266 & 208 & 48\\
GPT-5.6 Terra (low) & Run 1 & 447 & 264 & 207 & 51\\
 & Run 2 & 445 & 261 & 204 & 47\\
 & Run 3 & 449 & 265 & 207 & 47\\
\midrule
\multicolumn{6}{l}{\emph{Summary in percent}}\\
MiMo-V2.6-Pro & Mean $\pm$ SD & $91.77\pm0.12$ & $88.93\pm0.34$ & $86.94\pm0.64$ & $72.69\pm2.12$ \\
Nemotron-3.5-Super-VL & Mean $\pm$ SD & $91.22\pm0.71$ & $89.04\pm0.70$ & $86.39\pm0.87$ & $66.67\pm2.78$ \\
GPT-5.6 Terra (low) & Mean $\pm$ SD & $91.22\pm0.41$ & $88.37\pm0.70$ & $85.83\pm0.72$ & $67.13\pm3.21$ \\
\bottomrule
\end{tabular*}
\end{table}

MiMo leads Nemotron on mean Main by 0.56 points, smaller than either model's sample SD; Nemotron leads on Decision by 0.11 points. MiMo wins six of nine pairings on Main but only three on Decision (one tie in each). These pairings are dependent, not nine independent tests. Across the three runs per model, 16, 16 and 24 Decision positions change correctness for MiMo, Nemotron and Terra; on Main the counts are 13, 16 and 23, and score ranges are 1.25, 1.67 and 1.25 points. Hard ranges reach 4.17--5.56 points.

MiMo seeds 123 and 2026 each match 450 Full positions yet differ on ten (2.04\%); their disagreement counts are eight on Decision (2.68\%) and seven on Main (2.92\%). Historical IDs 7 and 8 differ on ten in each scope (2.04\%, 3.36\%, 4.17\%). Table~\ref{tab:ties} gives the matched Main comparison. Three repeats are a descriptive reference at their own settings, not a universal noise threshold for the historical panel.

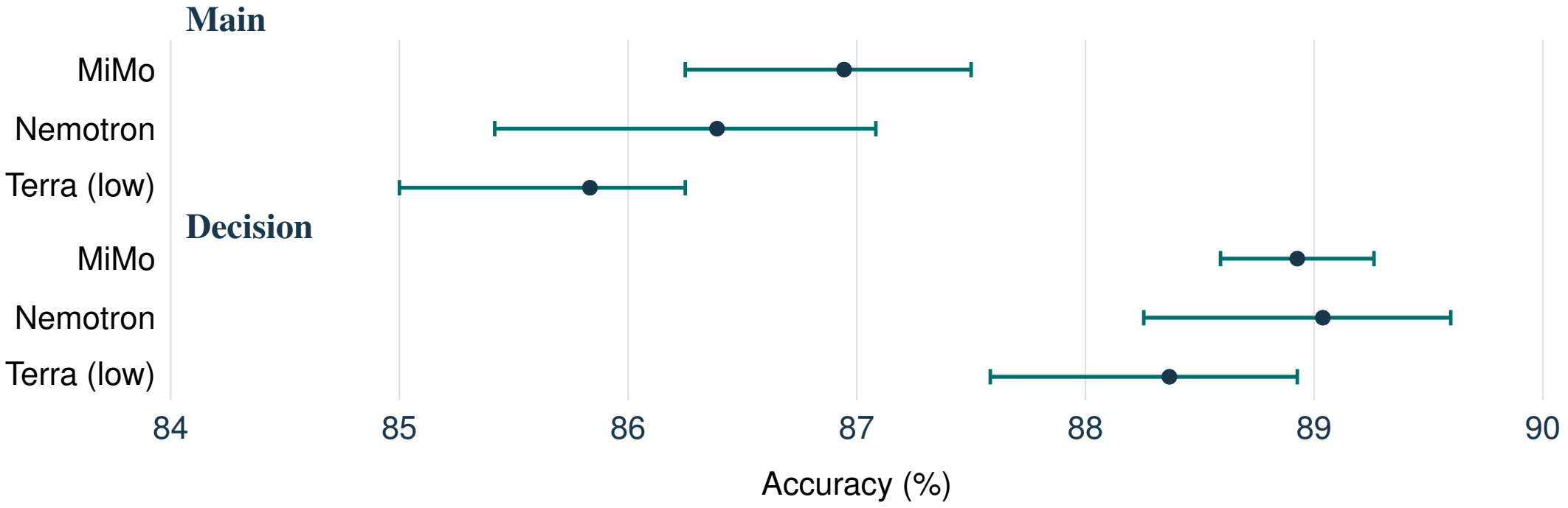
\begin{figure}[ht]
\centering
\begin{tikzpicture}[x=2.05cm,y=.53cm,font=\footnotesize\sffamily]
\foreach \x in {84,85,86,87,88,89,90}{
 \draw[black!12] ({\x-84},0.4)--({\x-84},6.5);
 \node[below,ink] at ({\x-84},.4){\x};
}
\node[left] at (0,6){MiMo};
\node[left] at (0,5){Nemotron};
\node[left] at (0,4){Terra (low)};
\node[left] at (0,2.8){MiMo};
\node[left] at (0,1.8){Nemotron};
\node[left] at (0,.8){Terra (low)};
\node[anchor=west,ink,font=\bfseries\footnotesize] at (0,6.85){Main};
\node[anchor=west,ink,font=\bfseries\footnotesize] at (0,3.35){Decision};
\foreach \y/\lo/\hi/\avg in {6/86.25/87.50/86.9444,5/85.4167/87.0833/86.3889,4/85.00/86.25/85.8333,2.8/88.5906/89.2617/88.9262,1.8/88.2550/89.5973/89.0380,.8/87.5839/88.9262/88.3669}{
 \draw[sea,line width=1pt] ({\lo-84},\y)--({\hi-84},\y);
 \draw[sea,line width=.9pt] ({\lo-84},\y-.13)--({\lo-84},\y+.13);
 \draw[sea,line width=.9pt] ({\hi-84},\y-.13)--({\hi-84},\y+.13);
 \fill[ink] ({\avg-84},\y) circle (2pt);
}
\node at (3,-1.05){Accuracy (\%)};
\end{tikzpicture}
\caption{Observed range (line) and mean (dot) across three runs per model. Ranges are not confidence intervals. The axis starts at 84\% to show small score differences.}
\label{fig:repeat}
\end{figure}

\section{Limitations and conclusion}
\key{Matching versus meaning.}A single reference may reject a valid alternative tool, equivalent date or paraphrase. In Figure~\ref{fig:flight}, ignoring only the free-text \texttt{ifade} value raises correct matches from two to six of 17; one variant repairs spelling and three rephrase, whereas eleven make no call. This sensitivity diagnostic is not a semantic correctness judgment. A revised scorer adds NFC and Turkish casing, recursive comparison, boolean/integer disambiguation and an error gate for the auxiliary no-call metric. Four of 13,720 outcomes change (three gains, one loss on Main), with no Main reordering. Recorded scores retain the legacy evaluator apart from the Muse parser correction, applied to both scoring variants; we have not independently adjudicated model outputs with human judges; such adjudication and multiple valid references remain future work.

\key{Uncertainty and selection.}Conversation bootstrap and swap tests condition on the frozen panel and assume independent dialogue blocks; shared authors and tools can violate this. Resampling authors instead (20,000 draws, same seed) uses 14 clusters on Main and 15 on Decision. The leading Main author-bootstrap interval $[-2.50,4.11]$ is narrower than the conversation interval $[-2.42,5.19]$; on Decision it is $[-2.03,3.37]$. Percentile intervals with few clusters may have poor coverage: these are exploratory, not evidence of improved precision. We do not combine repeat variance with item-sampling intervals. Pilot exclusions, difficulty labels and model-assisted distractor selection require prospective validation; no matched ablation isolates distractors and no English condition measures a Turkish language penalty.

\key{Availability and disclosure.}The TFCL Space and repository are access-restricted.\footnote{\raggedright TFCL: \url{https://huggingface.co/spaces/magibu/tfcl}. Repository: \url{https://github.com/canbingol/alet-benchmark}.} Data and menus require approval through gated Hugging Face access; code and recorded predictions require approval for the private repository. Journal reviewers will receive data, outputs, code, correctness matrix and analysis scripts. Restricted release aims to reduce contamination but does not establish its absence. Both authors are affiliated with MAGİBU, which develops Melez and hosts TFCL; the same criteria are applied to all configurations.

ALET provides a compact evaluation of contextual tool selection, exact arguments and restraint in Turkish conversations. Small leaderboard gaps need not imply stable ranks: report Decision as primary, Main for historical comparability, and paired disagreement, uncertainty and repeat variability alongside scores.

\section*{Acknowledgements}
We thank Ali Furkan Ak, Öner Aytaş, Gamze Çavuşoğlu, Salih Dede, Ahmet Ege, Görkem Ergüne, Ali Arda Fincan, Ahmet Semih Gümüş, Berkcan Gümüşışık, Kemal Efe Güzel, Muhammed Bakır Kurt, Muhammet Enes Nas, Semih Silistre, Umay Şamlı, Yusuf Şimşek, Mustafa Türk, Eren Yanic, Seda Nur Yazıcı, Ayşe Nur Yeşilova, and Resad Yılmaz for authoring scenarios, developing tools, conducting early evaluations, reviewing tool descriptions, reference actions, and dialogue histories, and coordinating collaborative sessions.

\begingroup
\renewcommand{\bibfont}{\footnotesize}
\setlength{\bibsep}{1.6pt}
\raggedright
\bibliographystyle{unsrtnat}
\bibliography{references}

\endgroup
\end{document}